\documentclass[conference, a4paper]{IEEEtran}
\IEEEoverridecommandlockouts
\usepackage{cite}
\usepackage{amsmath,amssymb,amsfonts}
\usepackage{algorithmic}
\usepackage{graphicx}
\usepackage{textcomp}
\usepackage{xcolor}
\usepackage{subcaption} % 

\usepackage[hidelinks]{hyperref}

\newcommand{\publicationyear}{2026}
\newcommand{\publicationvenue}{2025 IEEE 14th Global Conference on Consumer Electronics}
\newcommand{\publicationdoi}{10.1109/GCCE70022.2026.11819830}

\newcommand{\ieeecopyrightnotice}{%
  \textcopyright~\publicationyear\ IEEE.
  Personal use of this material is permitted.
}

\newcommand{\aamnotice}{%
  This is the author's accepted manuscript
  of a paper published in \publicationvenue.
  The final published version is available at
  \url{https://doi.org/\publicationdoi}.
}

\newcommand{\arxivnotice}{%
  \parbox{0.95\textwidth}{%
    \normalfont\footnotesize
    \raggedright
    \aamnotice
    \par\smallskip
    \ieeecopyrightnotice
  }%
}

\hypersetup{
  pdftitle={A Kitchen Equipment Layout Optimization Method to Reduce Cooking Time Using Evolutionary Algorithms},
  pdfauthor={
    Harukana Maeda, Hiroyasu Matsushima, Tomoki Yosihisa
  }
}
\def\BibTeX{{\rm B\kern-.05em{\sc i\kern-.025em b}\kern-.08em
    T\kern-.1667em\lower.7ex\hbox{E}\kern-.125emX}}
\begin{document}

\title{
    \arxivnotice
    \\[2ex]
    A Kitchen Equipment Layout Optimization Method\\
    to Reduce Cooking Time\\
    Using Evolutionary Algorithms
}
%タイトル案
%A Kitchen Equipment Layout Method to Reduce Cooking Time Accounting for Dynamic Worker Interference Using Evolutionary Algorithms（進化的アルゴリズムを用いた、動的干渉を考慮した調理時間短縮のための厨房設備レイアウト手法）
%A Kitchen Equipment Layout Method Using Genetic Evolutionary for Reducing Multiple Menus Cooking Time（進化的アルゴリズムを用いた、調理時間短縮のための厨房設備レイアウト手法）
%A Kitchen Equipment Layout Method Using Evolutionary Algorithms to Reduce the Cooking Time of All Workers（全作業員の調理時間短縮のための、進化的アルゴリズムを用いた厨房設備レイアウト手法）

\author{\IEEEauthorblockN{1\textsuperscript{st} Harukana Maeda}
\IEEEauthorblockA{
    \textit{Faculty of Data Science} \\
    \textit{Shiga University}\\
    Hikone, Japan \\
    s5023184@st.shiga-u.ac.jp
}
\and
\IEEEauthorblockN{2\textsuperscript{nd} Hiroyasu Matsushima}
\IEEEauthorblockA{
    \textit{Data Science and AI Innovation Research Promotion Center} \\
    \textit{Shiga University}\\
    Hikone, Japan \\
    hiroyasu-matsushima@biwako.shiga-u.ac.jp
}
\and
\IEEEauthorblockN{3\textsuperscript{rd} Tomoki Yoshihisa}
\IEEEauthorblockA{
    \textit{Faculty of Data Science} \\
    \textit{Shiga University}\\
    Hikone, Japan \\
    yoshihisa@biwako.shiga-u.ac.jp
}
% \and
% \and
% \and
}

\maketitle

%%%% アブストラクト %%%%
\begin{abstract}

%飲食サービス店において、複数メニューの調理時間短縮はサービス品質向上に繋がる。厨房内の設備配置は調理時間に大きく影響するが、複数の作業員による通路の混雑や設備の競合といった動的干渉を考慮した最適化は困難であった。本研究では、この動的干渉を再現するシミュレーション評価と、遺伝的アルゴリズム（GA）および分布推定アルゴリズム（EDA）による厨房設備配置手法を提案する。評価実験の結果、提案手法を用いることで、制約の厳しい条件下でも、実用的な時間内で調理時間を短縮可能な配置を導出できることを確認した。

In food services establishments, reducing the cooking time for multiple menu items contributes to enhancing the service quality. 
In particular, the layout of kitchen equipment significantly affects cooking time. 
However, it is difficult to optimize the layout because the number of possible combinations for equipment arrangement is enormous, and predicting the cooking time is highly time-consuming.
This study aims to solve this challenge by combining following two methods:
evaluation of kitchen equipment layouts using a simulation considering dynamic interferences, and performing multi-objective optimization using evolutionary algorithms.
Experimental results demonstrate that the proposed method can derive layouts capable of reducing cooking time within a practical computational time.

\end{abstract}


%%%% イントロ %%%%
\section{Introduction}
%飲食サービス店において、業務の効率化は店舗の回転率やサービス品質の向上に不可欠である。特に厨房内の設備レイアウトは、作業員の動線や作業効率に大きな影響を与える。しかし、厨房環境には給排水管の配置や衛生管理上のゾーニングなど、物理的・機能的な制約が多数存在するため、効率的かつすべての制約を満たすレイアウトを経験のみで構築・評価することは極めて困難である。
In restaurants, operational efficiency is important for improving service quality. 
In particular, the layout of kitchen equipment such as refrigerators, microwaves, and stoves, significantly affects staff movement flow and work productivity. 
However, kitchen environments are subject to several physical and functional constraints, such as the placement of water supply and drainage pipes and the separation of sanitary areas.
Therefore, it is difficult to design and evaluate an efficient layout. Conventionally, the layouts are designed based on the designers' experiences.

%施設配置問題（Facility Layout Problem; FLP）の解決策として、進化計算に基づく最適化手法を提案した先行研究がいくつかある。しかし、既存研究の多くは客席配置の最適化や静的な設備間距離の最小化に留まっている。
Some previous studies have proposed optimization methods based on evolutionary computation for solving the Facility Layout Problem (FLP).
However, much of the existing research has focused on the optimization of seating arrangements or the minimization of static inter-facility distances. 
%本研究では、複数の作業員が並行して異なるメニューを調理し、各作業員が1つのメニューを担当する状況を想定する。厨房において、このような並行調理作業は、狭い通路でのすれ違いや共有設備の使用待ちといった動的干渉を引き起こす可能性がある。したがって、厨房設備間の物理的距離を最小化するだけでは、総調理時間を短縮するには不十分である。
In this study, we consider a situation in which multiple workers cook different menu items in parallel, with each worker responsible for one menu item. 
In kitchens, such parallel cooking operations can cause dynamic interference, such as passing through narrow aisles or waiting to use shared equipment.
Consequently, minimizing only the physical distances between kitchen equipment is insufficient to reduce total cooking time.
%さらに、既存研究において評価指標としてよく用いられる厨房設備間の物理的距離は、評価が比較的単純である一方で、動的干渉を考慮した調理時間のシミュレーションには多大な計算コストを要する。
Furthermore, while the physical distance between kitchen equipment---often used as an evaluation metric in existing studies---is relatively simple to evaluate, simulating cooking time while accounting for dynamic interference incurs substantial computational costs.

%本研究では、作業員間の動的干渉をシミュレーションで評価し、そのうえで最適な厨房設備配置を探索する手法を提案する。厳しい物理的制約のもとで効率的な探索を行うため、解を一つずつ段階的に組み立てるアプローチを取り入れた、遺伝的アルゴリズム（GA）と分布推定アルゴリズム（EDA）を実装し、性能を比較した。
This study proposes a simulation-based method for evaluating dynamic interference in kitchen operations to find effective placements of kitchen equipment.
In this research, to search efficiently under strict physical constraints, genetic algorithm (GA) and estimation of distribution algorithm (EDA) were implemented and compared.
%本手法の目的は、現実的な計算時間内で複数メニューの調理時間を短縮できる実用的な厨房レイアウトを導出することである。
%The objective is to derive practical layouts that reduce cooking times for multiple menu items within a practical computational time. 
%以下に本研究の貢献を追記
%本研究の主な貢献は以下の2点である。第一に、作業員が狭い通路ですれ違う際の移動遅延や、共有設備の待ち時間といった動的干渉を明示的に考慮した評価手法を提案する点である。第ニに、レイアウト設計を多目的最適化問題として定式化し、進化アルゴリズムを用いた構成的アプローチを採用することで、無効解の生成を排除し、厳格な物理的制約の下でも実用的なレイアウトを効率的に導出できることを実証する点である。
The main contributions of this study are as follows: 
First, we introduce an evaluation method that explicitly accounts for dynamic interference, such as movement delays when workers pass each other in narrow aisles and waiting times for shared equipment. 
Second, we define the layout design as a multi-objective optimization problem and demonstrate that a constructive approach using evolutionary algorithms can efficiently derive practical layouts under strict physical constraints by eliminating the generation of invalid solutions.

%%%% 関連研究 %%%%
\section{Related work}
%厨房や施設のレイアウト最適化手法は、過去にいくつか提案されている。Shimmuraらは、厨房シミュレーションを用いてスタッフの移動距離を削減するレイアウト改善手法を示した [1]。
%追記↓
%しかし、彼らのアプローチの評価は静的な物理的距離の最小化に依存しており、複数の作業員同士の影響や動的干渉については対処されていない。
%また、厳しい配置制約に対処するため、Tateらは遺伝的アルゴリズム（GA）を用いた構成的なアプローチを提案し [2]、Hauschildらは制約の強い問題における分布推定アルゴリズム（EDA）の有効性を示している [3]。
%多くのレイアウト最適化手法が提案されてきた一方で、これらの研究は静的距離の最小化に焦点を当ててきた。したがって本研究では、動的干渉を評価する新しいアプローチを提案する。
Several methods have been proposed for optimizing kitchen and facility layouts.
Shimmura et al. demonstrated the effectiveness of a layout improvement method that reduces staff travel distance using kitchen simulation \cite{shimmura2017}.
%追記↓
However, the evaluation of their approach relies on minimizing static physical distances, leaving the interactions among multiple workers and dynamic interference unaddressed.
To address strict placement constraints, Tate and Smith proposed a constructive approach using GA \cite{Tate95}, while Hauschild and Pelikan demonstrated the effectiveness of an EDA for problems with strong constraints \cite{Hauschild2011}.
Although many layout optimization methods have been proposed, these studies have focused on minimizing static distances. Therefore, in this study, we propose a new approach that evaluates dynamic interference.

%%%% 提案手法 %%%%
\section{Proposed method}

\begin{figure}[htbp]
    \centering
    \includegraphics[width=0.75\columnwidth]{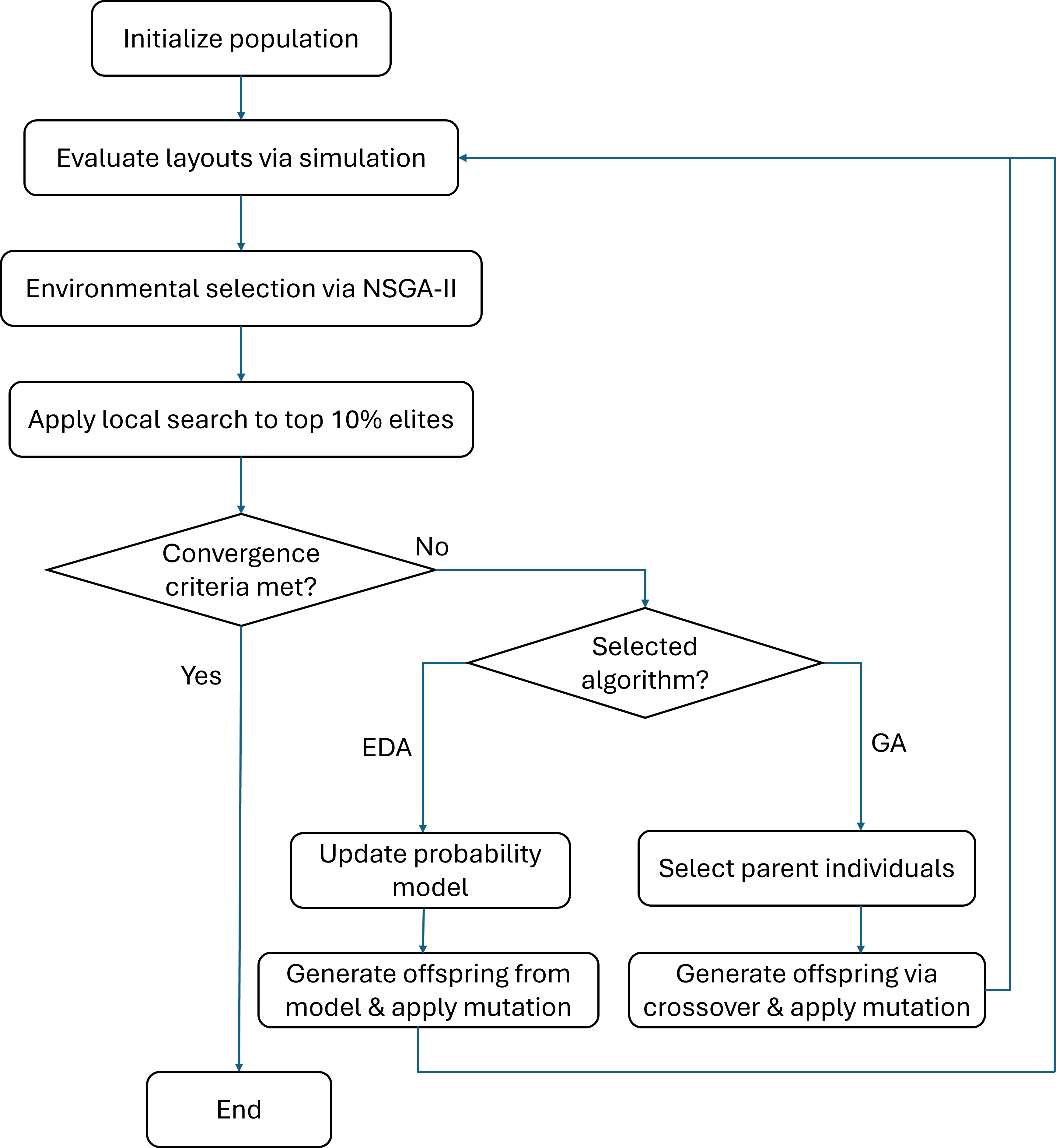} 
    \caption{Process flow of the proposed method}
    \label{fig:flowchart}
\end{figure}

%最適な厨房設備レイアウトを見つけるための重要な要素は、高速な調理時間シミュレーションと高速な探索アルゴリズムの2つである。
There are two key components to finding optimal kitchen equipment layouts, a fast cooking time simulation and a fast search algorithm.
The overall process flow of the proposed optimization method integrating these components is illustrated in Fig. \ref{fig:flowchart}.

%第一に、高速な調理時間シミュレーションに関して、計算コストを削減することが重要である。計算コストを削減するため、厨房空間を幅W、奥行きHの2次元グリッドに離散化し、各設備を均一な1×1のグリッドセルとして扱う。
First, regarding the fast cooking time simulation, it is important to reduce the computational cost.
To reduce computational cost, the kitchen space is discretized into a two-dimensional grid of width W and depth H, with each piece of equipment treated as a uniform $1 \times 1$ grid cell.
%レイアウトを効率的に評価するために、状態変化が発生した時点でのみシステム時刻を更新し、無駄な計算ステップを排除するイベント駆動型の離散イベントシミュレーションが用いられる。
%現実的な移動をシミュレートするため、幅優先探索（BFS）を用いて最短経路が動的に計算される。
%作業員がタスクを実行するために設備間を移動する際、シミュレーションは向きの変更や、狭い通路でのすれ違いに対する特定の時間ペナルティを考慮する。共有設備については先着順のルールが適用され、後着者の待機時間は総調理時間に厳密に加算される。
An event-driven discrete simulation is used to evaluate the layouts efficiently by updating the system time only when state changes occur, thereby eliminating redundant computational steps.
To simulate realistic movements, Breadth-First Search (BFS) is employed to dynamically calculate the shortest paths.
When workers move between facilities to perform tasks, the simulation considers specific time penalties for changing direction or passing near each other in narrow aisles. 
A first-come, first-served rule is applied to shared equipment, and the waiting times for latecomers is strictly added to the total cooking time.
%Discrete event simulation is used to evaluate the layouts. 
%When workers move between facilities to perform tasks, the simulation considers factors such as reduced walking speed when workers pass each other in narrow aisles and waiting time when multiple workers attempt to use the same equipment simultaneously.
%そのような干渉を考慮に入れた上で総調理時間を算出することで、この手法は単に静的な移動距離に基づく方法よりも現実的な評価を可能にします。
By calculating the total cooking time while considering such interference, this approach enables a more realistic evaluation than methods based only on static travel distances.
%計算コストをさらに削減するため、回転や鏡像反転といった幾何学的対称性に起因する重複評価を避けるために、対称性の正規化技術が用いられる。
% この技術は、等価なレイアウトを標準化された文字列IDに変換し、最小のIDを持つレイアウトを代表レイアウトとして選択する。
% さらに、評価済みのレイアウトIDとそのシミュレーション結果を保存するために、キャッシュ機構が使用される。
% 探索中に同一のレイアウトが生成された場合、過去に計算された結果が即座に取得される。
% この手法は無駄なシミュレーションを排除し、全体の計算コストを大幅に削減する。
To further reduce computational cost, a symmetry normalization technique is used to avoid redundant evaluations caused by geometric symmetries, such as rotations and reflections. 
This technique converts equivalent layouts into a standardized string ID and selects the layout with the smallest ID as the representative layout. 
Furthermore, a caching mechanism is used to store evaluated layout IDs and their simulation results. 
If an identical layout is generated during the search, the previously calculated result is immediately retrieved. 
This method eliminates redundant simulations and significantly reduces the overall computational cost.

%第二に、高速な探索アルゴリズムに関して、GAとEDAの2つのアプローチを使用する。GAとEDAの双方において、厨房設備の配置を決定するために構成的アプローチが用いられる。このアプローチは、壁際への配置や隣接要件などの物理的および機能的制約を順次チェックし、これらの制約を満たす有効な座標にのみ設備を配置する。この手法により無効な解の生成が排除され、探索効率が大幅に向上する。
Second, regarding the fast search algorithm, we use two approaches, GA and EDA. 
In both GA and EDA, a constructive approach is used to determine the placement of kitchen equipment.
This approach sequentially checks physical and functional constraints, such as wall-side positioning and adjacency requirements, and the accessibility of all equipment, and places equipment only at valid coordinates that satisfy these constraints.
This method eliminates the generation of invalid solutions and significantly enhances search efficiency.
%%%% 実装 %%%%
\section{Implementation}
%提案手法を評価するため、実用的な厨房を想定する。この想定に基づき、5×5のグリッド上に10種類の設備と3人の作業員を配置した仮想厨房環境を実装した。この設定では、3人の作業員が並行して3つの異なるメニューを調理し、各作業員が1つのメニューを担当すると想定した。
%各作業員には、割り当てられたメニューに対応する特定の調理タスクの手順が割り当てられた。
%シミュレーションは、作業員1が自身のタスクループを10周した時点で終了するように設定され、完了時点における1ループあたりの平均調理時間が評価値として使用された。
%提案手法は多目的最適化問題として定義され、各作業員のタスク完了時間を個別の目的関数として使用した。
%提案する設定には3人の作業員が含まれるため、具体的には3目的最適化問題として定式化される。
%追記↓
%単なる総調理時間の最小化は、特定の作業員に負担を集中させる傾向がある。パレート最適解を探索することで、提案手法は作業員間の作業負荷のバランスが取れた多様なレイアウト案を提供することができる。

To evaluate the proposed method, we assume a practical kitchen. Based on this assumption, a virtual kitchen environment was implemented on a $5 \times 5$ grid, featuring ten types of equipment and three workers. 
In this setting, the three workers were assumed to prepare three different menu items in parallel, with each worker responsible for one menu item. 
%Each worker was assigned a specific sequence of cooking tasks with predefined processing times corresponding to the assigned menu item.
%以下のように追記
Each worker was assigned a specific sequence of cooking tasks corresponding to the assigned menu item, with predefined task completion times at each equipment.
The simulation was configured to terminate when Worker 1 successfully completed 10 iterations of their task loop, and the average cooking time per single loop at completion was used as the evaluation value.
Our proposed method is defined as a multi-objective optimization problem, in which the task completion time of each worker was used as a separate objective function.
Given that the proposed setting involves three workers, it is specifically formulated as a three-objective optimization problem.
Minimizing only the total cooking time tends to concentrate the workload on a specific worker. By exploring Pareto optimal solutions, the proposed method can provide diverse layout options that balance the workload among workers.

%パレート最適解を探索するため、多目的最適化の枠組みとしてNSGA-IIを採用した。このアルゴリズムは、過去の評価結果に基づいて有望なレイアウト構成の情報を効率的に管理・更新し、パレートランクおよび混雑度距離の計算を通じてエリート保存を行う。
%NSGA-II\cite{Deb02}, a genetic algorithm designed for multi-objective optimization problems, was used to search for the Pareto optimal solutions.%追記↓
To search for the Pareto optimal solutions, we adopted NSGA-II \cite{Deb02} as shared multi-objective optimization framework. 
This algorithm efficiently manages and updates promising layout configurations based on past evaluations, performing elite preservation through Pareto ranking and crowding distance calculations.

%GAのアプローチでは、物理的制約を満たしつつ新しい候補解を生成するため、アルゴリズムは親個体から設備の位置を継承しようと試みる。各設備について、まず一方の親の位置をチェックする。その位置が無効であれば、もう一方の親の位置をチェックする。両方とも無効である場合は、利用可能な有効座標がランダムに割り当てられる。
In the GA approach, to generate new candidate solutions while satisfying the physical constraints, the algorithm attempts to inherit equipment positions from parent solutions. For each equipment item, it first checks the position from one parent. If that position is invalid, it checks the position from the other parent. If both are invalid, an available valid coordinate is randomly assigned.

%もう一つのアプローチはEDAの使用である。EDAは、解の探索中に個体の集合から確率分布モデルを構築する。そして、EDAはこのモデルに基づいて新しい候補解を生成する。無効なレイアウトの生成を防ぐため、各設備を配置する際、現在利用可能な有効座標のみを考慮して確率を再計算する。そして、新しい候補解はこれらの調整された確率に基づいて生成される。
The other approach is the use of EDA.
EDA constructs a probability distribution model from a set of individuals during solution search.
EDA then generates new candidate solutions based on this model.
To prevent the generation of invalid layouts, it recalculates the probabilities considering only the currently available valid coordinates when placing each equipment item. New candidate solutions are then generated based on these adjusted probabilities.

%集団の多様性を維持し、新しいレイアウト構成を探索するために、設備の位置をランダムに変更する突然変異演算子を適用した。さらに、生成されたレイアウトを洗練させるために、設備の位置交換や向きの変更を試行する局所探索メカニズムを組み込み、探索能力を向上させ、アルゴリズムが局所解に収束するのを防いだ。
In both approaches, to maintain population diversity and explore novel layout configurations, a mutation operator was applied to randomly alter equipment positions. 
Furthermore, a local search mechanism, which attempts to swap equipment positions and change their orientations, was implemented to refine the generated layouts, improving exploitation capability and preventing the algorithm from converging to local optima.

%GAとEDAはともにPythonで実装され、シミュレーション評価を高速化するために並列処理を利用した。
%最適化に用いられた主なパラメータはTable 1にまとめられている。
%最適化プロセスは、固定された世代数ではなく、解の品質安定化に基づいて動的に終了するように設定した。
%具体的には、現在のアーカイブと50世代前のアーカイブにおいて共通しない解の割合として定義される、パレート最適解集合の入れ替わり率が1%を下回った時点で探索を終了する。
Both GA and EDA were implemented in Python, and parallel processing was utilized to accelerate the simulation evaluation. 
The parameters used for optimization are summarized in Table \ref{tab:params}.
The optimization process was configured to terminate dynamically based on the stability of solution quality rather than a fixed number of generations.
Concretely, the search terminates when the turnover rate of the archived Pareto optimal solutions---defined as the proportion of unshared solutions between the current archive and the archive from 50 generations prior---falls below $1\%$.
%この閾値は、実用的な厨房レイアウトへと解が十分に収束することを保証しつつ、計算時間が過大になるのを防ぐために、経験的に設定された。
This threshold was set heuristically to prevent excessive computational time while ensuring that the solutions adequately converge to practical kitchen layouts.

%%%% 設定パラメータ %%%%
% 表は以下で作成可能
% \begin{table}[]
%     \centering
%     \begin{tabular}{c|c} %列の数を決める
%          &  \\ 
%          & 
%     \end{tabular}
%     \caption{Parameter settings.}
%     \label{tab:params}
% \end{table}

\begin{table}[t]
    \centering
    \caption{Parameter values for optimization }
    \label{tab:params}
    \begin{tabular}{l|c|p{4cm}}
        \hline
        \textbf{Parameter} & \textbf{Value} & \textbf{Description} \\ \hline
        GA/EDA rate & $0.7$ & Proportion of next-generation individuals generated via GA or EDA \\
        Mutation rate & $0.3$ & Proportion of next-generation individuals generated via mutation \\
        Convergence interval & $50$ & Generation interval compared for convergence evaluation \\
        Convergence threshold & $\le 1\%$ & Borderline of improvement rate for archive individuals \\
        Local search target & Top $10\%$ & Proportion of elite individuals subjected to local search \\ \hline
    \end{tabular}
\end{table}

%%%% 評価 %%%%
\section{Evaluation}
%提案手法の探索性能と実行効率について、ランダムサーチをベースラインとした比較実験を通じて定量的に評価した。ランダムサーチは厨房の制約を満たす実行可能解を無作為に生成・評価する。評価指標には、収束までに発見したパレートフロントの個体の評価値から算出したハイパーボリュームと、収束までに要した総実行時間（秒）を採用した。
%追記↓
%ハイパーボリュームは収束したパレートフロントの収束性と多様性の双方を測定するものであり、値が大きいほど優れた解集合であることを示す。
%ハイパーボリュームを計算するためには、参照点が必要となる。本研究では、10,000回のランダムサンプリングを行ってタスク完了時間の最大値を推定し、その最大値の1.1倍を参照点として設定した。
%同一の計算機環境にて、各手法につき独立して30回の試行を行い、その平均値を最終的な評価データとして採用した。
The search performance and computational efficiency of the proposed method were evaluated through comparative experiments using random search as a baseline. 
The random search method generates and evaluates feasible solutions that satisfy kitchen constraints at random. 
The evaluation metrics adopted were the hypervolume \cite{Zitzler2003} of the converged Pareto front and total execution time. 
The hypervolume measures both the convergence and diversity of the Pareto front, with a larger value indicating a superior set of solutions.
To calculate the hypervolume, a reference point is required. In this study, we performed 10,000 random samplings to estimate the maximum task completion times and set the reference point to 1.1 times these maximum values.
Each method was run 30 times independently, and mean values are reported.

%本研究では、6つの探索手法を比較した。本文および図での明確化のため、次のように表記する：10万回および100万回の評価を行ったランダムサーチをRS (100k) および RS (1M)、突然変異と局所探索を含まないベースアルゴリズムをBase GA および Base EDA、これらのメカニズムを組み込んだ提案アルゴリズムをGA および EDAとする。
%図1に結果を示す。縦軸はハイパーボリュームと実行時間、横軸は探索手法である。4つの進化計算アプローチすべてが、RSのベースラインよりもはるかに高いハイパーボリューム値を達成した。結果は、提案したGAとEDAが、それぞれのベースバージョンよりも高いハイパーボリューム値を達成したことを示している。さらに、提案した2つのアルゴリズムを比較すると、EDAの方がGAよりもわずかに大きなハイパーボリュームを獲得したことがわかる。RS (1M) は、膨大な数の候補解を生成し評価しなければならないため、実行に非常に長い時間を要した。
In this research, six search methods were compared. For clarity in the text and figures, they are denoted as follows: random search with 100,000 and 1,000,000 evaluations as RS (100k) and RS (1M); the base algorithms without mutation and local search as Base GA and Base EDA; and the proposed algorithms incorporating these mechanisms as GA and EDA.

\begin{figure}[t]
    \centering
    \begin{minipage}[b]{0.49\columnwidth}
        \centering
        \includegraphics[width=\columnwidth]{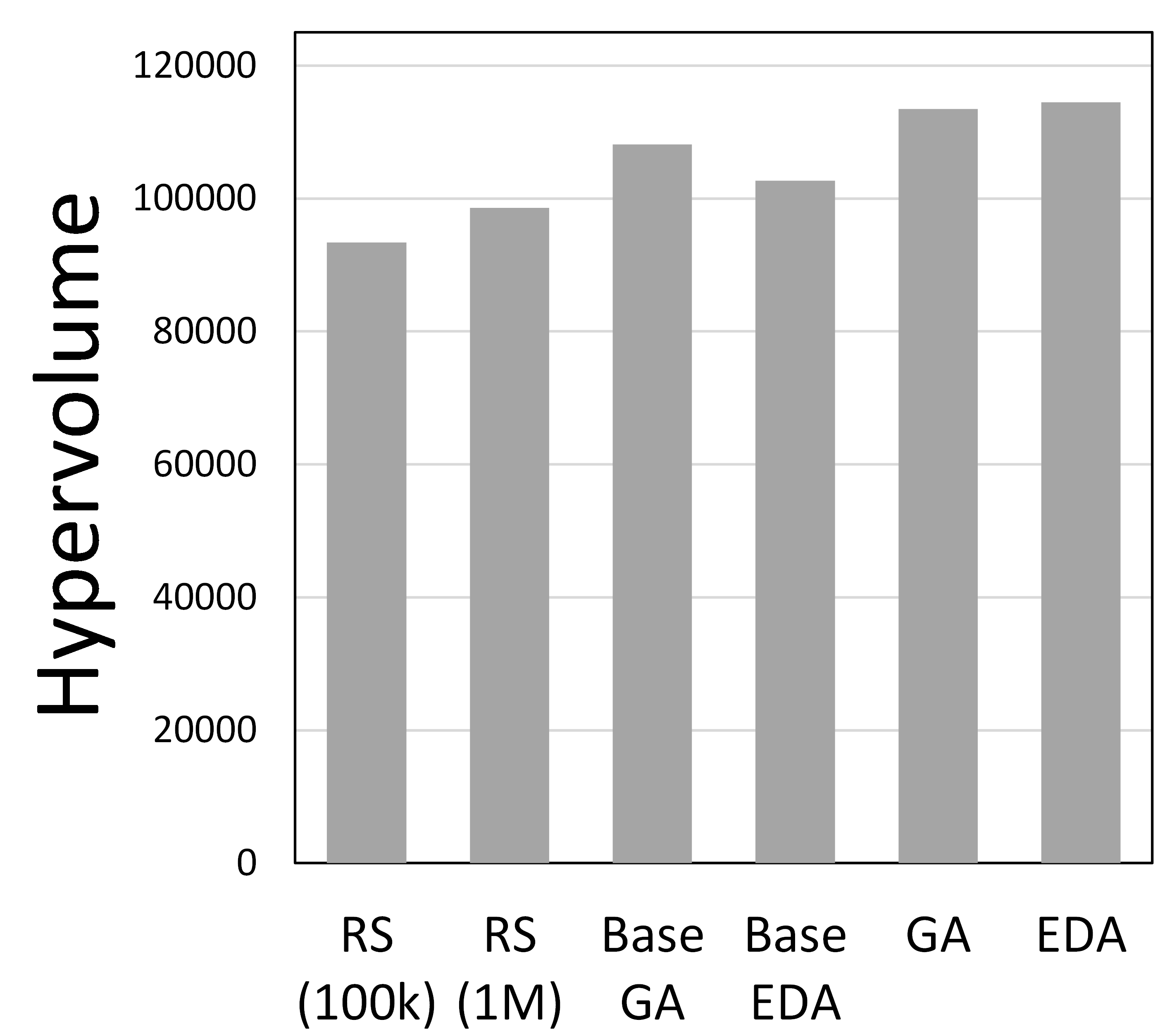}
        %\subcaption{Hypervolume}
        \label{fig:hypervolume}
    \end{minipage}
    \begin{minipage}[b]{0.49\columnwidth}
        \centering
        \includegraphics[width=\columnwidth]{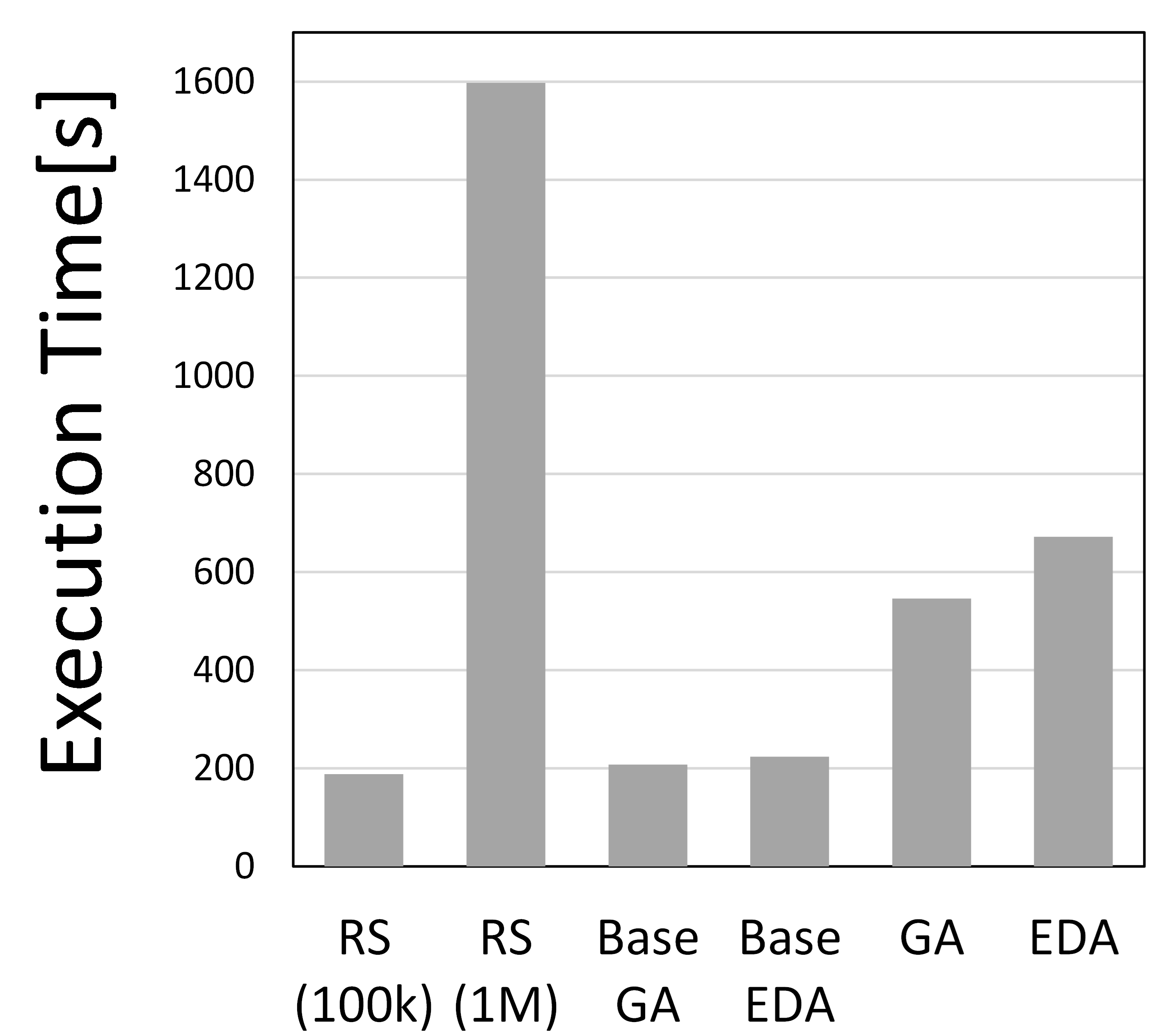}
        %\subcaption{Execution time}
        \label{fig:exectime}
    \end{minipage}
    % \includegraphics[width=0.23\textwidth]{ハイパーボリューム2.png} % {}にファイル名
    % \includegraphics[width=0.23\textwidth]{実行にかかった時間2.png} % {}にファイル名
    % \caption{left) Hypervolume. right) Excecution Time.} 
    \caption{Experimental results}
    \label{fig:results}
\end{figure}

Fig. \ref{fig:results} shows the results. The vertical axes are the hypervolume and the execution time, and the horizontal axis is the search methods.
All four evolutionary approaches achieved much higher hypervolume values than RS baselines.
The results demonstrated that the proposed GA and EDA achieved higher hypervolume values than their respective base versions.
Furthermore, a comparison between the two proposed algorithms reveals that the EDA attained a slightly larger hypervolume than the GA. 
RS (1M) required a much longer execution time because it had to generate and evaluate a large number of candidate solutions.

%結果は、提案手法が効率的なレイアウトを生成するのに有効であることを示している。しかし、現在のGAとEDAの探索性能は実行ごとに依然としてばらつきがあり、アルゴリズムが局所解に陥る可能性を示唆している。これはおそらく、現在のGAとEDAが厨房設備レイアウトのような複雑な多目的最適化タスクには不十分であるためと考えられる。この問題は、施設配置問題により特化した進化計算アルゴリズムを開発することで解決できると考えられる。
The results show that the proposed method is effective in generating efficient layouts.
However, the search performance of the current GA and EDA still varies across runs, suggesting that the algorithms may fall into local optima.
This is likely because the current GA and EDA are insufficient for complex multi-objective optimization tasks such as kitchen equipment layout. This issue could be resolved by developing evolutionary algorithms that are more specialized for facility layout problems.

% 図はアップロードして，{} で参照するようにする

%%%% まとめ %%%%
\section{Conclusion}
%本研究では、作業員間の動的干渉を考慮したシミュレーションと進化計算を統合することにより、複数のメニューの調理時間を短縮するために設計された厨房設備レイアウトの最適化手法を提案した。実験結果は、提案手法がランダムサーチよりも優れたパレートフロント品質を持つレイアウトを取得できることを示した。今後の課題として、より高度な探索アルゴリズムの調査と、シミュレーションの性能向上に焦点を当てる。
In this study, we proposed a layout optimization method for kitchen equipment designed to reduce the cooking time for multiple menu items by integrating simulation, which accounts for dynamic interference among workers, with evolutionary computation. 
The experimental results showed that the proposed method can obtain layouts with better Pareto-front quality than random search. 
Future work will focus on investigating more sophisticated search algorithms and improving the performance of the simulation.

%謝辞
\section*{Acknowledgement}
This work was supported by JSPS KAKENHI Grant Numbers JP26K14993, JP26H02551, and JP25K15077.
Also, this work was supported by MEXT Supporting Pioneering Research through AI for 1,000 Discovery challenges Program (SPReAD) Japan Grant Number JPMXP1726302004.

%%%% 参考文献 %%%%
% reference.bib に記入する．参照しないとリストアップされない．
\bibliographystyle{IEEEtran}
% \bibliography{IEEEabrv,reference}
\bibliography{reference}

% \bibitem[]{}
% \end{thebibliography}

% \vspace{12pt}
% \color{red}
% IEEE conference templates contain guidance text for composing and formatting conference papers. Please ensure that all template text is removed from your conference paper prior to submission to the conference. Failure to remove the template text from your paper may result in your paper not being published.

\end{document}